\documentclass[11pt]{article}
\usepackage[preprint]{acl}
\usepackage{iftex}
\ifPDFTeX
  \usepackage[T1]{fontenc}
  \usepackage{times}
\else
  \usepackage{fix-cm}
  \usepackage{fontspec}
  \IfFontExistsTF{Times New Roman}{\setmainfont{Times New Roman}}{\setmainfont{TeX Gyre Termes}}
\fi
\usepackage{latexsym}
\usepackage{microtype}
\usepackage{graphicx}
\usepackage{amsmath}
\usepackage{amsfonts}
\usepackage{algorithm}
\usepackage{algpseudocode}
\usepackage{booktabs}
\usepackage{tabularx}
\title{STA: Stage--Turn--Anchor Scheduling for Knowledge Distillation\\ in Multi-Turn Domain-Specific Dialogue}

\author{%
  {\bfseries Yanjiang Chen, Peihe Zhang, Jian Zhang, Jianyi Yang}\\
  {\bfseries Qiqi Luo, Jinguang Zheng}\thanks{Corresponding author.}\\
  {\normalfont Ant Group}\\
  {\normalfont \{yanjiang.cyj, peihe.zph, zhicheng.zj, yangjianyi.yjy,}\\
  {\normalfont luoqiqi.lqq, zhengjinguang.zhen\}@antgroup.com}%
}

\begin{document}
\maketitle
\setcounter{dbltopnumber}{1}

\begin{abstract}
Knowledge Distillation (KD) offers an effective way to reduce the cost of deploying domain-specific Large Language Models (LLMs).
In multi-turn dialogue, teacher supervision of student-generated responses provides direct, response-conditioned feedback that can refine the student's generation quality during training.
However, when a student deviates from a reference response, the recorded continuation may become inconsistent or irrelevant, while discarding it removes demonstrations of how later decisions adapt to user feedback.
To address this challenge, we propose \textbf{Stage--Turn--Anchor Scheduling (STA)}, a KD framework for multi-turn domain-specific dialogue that integrates three complementary components: Stage, Turn, and Anchor.
Specifically, Stage combines a reference-only warm-up with a single-peaked generation schedule.
Turn samples an eligible turn uniformly and truncates the example after the student's response.
Anchor progressively raises the lower bound on the expected share of complete dialogues per batch.
We evaluate STA on our private financial customer service dataset through live interactions with domain professionals acting as customers.
Our 8B student achieves a mean task completion rate of 78.2\%, just 1.0 percentage point below the 32B teacher and 3.9 percentage points above the strongest student baseline score.
Ablation studies, experiments on seven public benchmarks, and further multi-turn analyses provide additional evidence of STA's effectiveness.
\end{abstract}

\begin{figure}[t]
\centering
\includegraphics[width=\columnwidth]{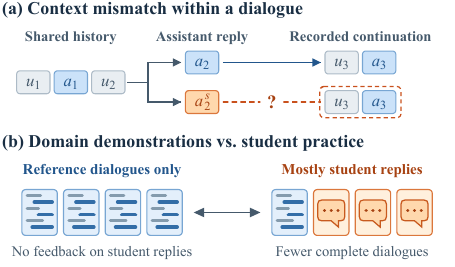}
\caption{Two challenges in multi-turn dialogue distillation. (a) The recorded user reply may no longer fit a new question at the second turn. (b) In a fixed-size batch, each student-generated example (orange) replaces a complete reference dialogue (blue).}
\label{fig:sta-challenge}
\end{figure}

\section{Introduction}
\label{sec:introduction}

In domains such as financial customer service, legal consultation, and medical question answering, LLMs must clarify user intent and gather information over multiple turns while adhering to domain-specific rules~\citep{atreya2026helping,yuan2026lecode,liu2025interactive}.
Although domain-adapted LLMs can perform these tasks effectively, their high inference costs limit deployment at scale~\citep{bercovich2025puzzle}.
KD offers a way to reduce these costs by transferring domain expertise from a large teacher model to a smaller, more efficient student~\citep{hinton,howell2022domain}.

In multi-turn dialogue, a student's response can shape what information users provide next and in what order, even when they share the same goal~\citep{multiwoz,sgd,cheng2022interactive}.
When KD relies solely on reference dialogues, the student learns from fixed dialogue histories.
At inference time, however, the student's own responses and user feedback shape the dialogue history~\citep{ross2011dagger,sampling,gkd}.
This mismatch matters because errors in early turns can affect subsequent responses~\citep{mteval,laban2026lost}.
To narrow this gap, Generalized KD (GKD)~\citep{gkd} trains the student on its own responses under teacher supervision.
\mbox{DistiLLM}~\citep{distillm} reuses these responses across training steps to reduce generation costs.
In multi-turn settings, \mbox{ReOPD}~\citep{reopd} preferentially samples earlier prefixes of teacher trajectories.

However, these methods primarily address how to supervise student responses under shifted histories, while leaving the instructional role of complete reference dialogues less explicit.
In multi-turn supervised fine-tuning (SFT), an entire dialogue often constitutes a single training instance, with multiple assistant turns contributing to the loss~\citep{llamafactory}.\footnote{For example, \href{https://github.com/hiyouga/LLaMA-Factory/blob/main/src/llamafactory/hparams/data_args.py}{LLaMA-Factory} and \href{https://swift.readthedocs.io/en/v4.6/Instruction/Command-line-parameters.html}{MS-SWIFT 4.6} include all assistant responses in the SFT loss by default.}
A reference dialogue thus serves two purposes: it provides context for the student's response and demonstrates how user feedback guides subsequent decisions.
Training on the student's own responses in this setting presents two related challenges.
First, retaining the recorded continuation after the student changes a response may compromise dialogue coherence.
As illustrated in Figure~\ref{fig:sta-challenge}(a), the customer's original reply may no longer answer the student's new question.
Restricting generation to the final turn avoids this problem but limits opportunities to practice clarifying user intent and gathering information.
Second, truncating the dialogue after the student's response avoids incompatible feedback but removes demonstrations of subsequent decisions.
As illustrated in Figure~\ref{fig:sta-challenge}(b), each truncated example displaces a complete reference dialogue in a fixed-size batch.
Relying too heavily on such examples can thus limit what the student learns from complete interactions.

To address these challenges, we propose \textbf{STA}, a distillation framework for multi-turn domain-specific dialogue.
The key idea is to let the student explore alternative responses while keeping recorded feedback paired with the decisions that elicited it.
Specifically, Stage combines a warm-up phase on complete reference dialogues with a single-peaked generation schedule.
Turn uniformly samples an eligible assistant turn and truncates the resulting example at the student's response to maintain dialogue coherence.
Anchor progressively lowers the probability of marking a reference dialogue for replacement, raising the lower bound on the expected share of complete dialogues in each batch.
Together, these components balance student exploration with the preservation of complete domain-specific demonstrations.
We use STA to distill a 32B teacher into an 8B student on our private financial customer service dataset.
12 domain experts assess task execution, compliance and safety, and response quality based on the live interactions.
The results show that the student achieves a mean task completion rate of 78.2\%, just 1.0 percentage point below the teacher and 3.9--8.9 percentage points above the six student baselines.
Ablation studies and experiments on seven public benchmarks further support the effectiveness of STA.

Our main contributions are as follows:
\begin{itemize}
    \item We formulate and address two challenges in distilling from complete multi-turn dialogues: maintaining dialogue coherence and preserving domain-specific demonstrations during student exploration.
    \item We propose \textbf{STA}, a unified distillation framework that enables the student to asynchronously explore alternative responses while dynamically maintaining a lower bound on the expected proportion of complete reference dialogues.
    \item We demonstrate the effectiveness of STA on our private financial dataset and seven public benchmarks. We have also deployed an STA-trained model that serves customers directly in a production financial service system.
\end{itemize}

\section{Related Work}
\label{sec:related-work}

\subsection{Knowledge Distillation for Generative Language Models}
\label{sec:generative-kd}

KD for generative language models involves two key choices: the distillation objective and the training sequences.
Conventional KD~\citep{hinton} minimizes forward Kullback--Leibler (KL) divergence to match the teacher's output distribution.
In contrast, \mbox{MiniLLM}~\citep{minillm} adopts reverse KL divergence to mitigate the overestimation of low-probability outputs under the teacher distribution.
Sequence-level KD (\mbox{SeqKD})~\citep{seqkd} trains on teacher-generated sequences, whereas ImitKD~\citep{lin2020imitkd} and GKD~\citep{gkd} use teacher supervision on student-generated sequences.
\mbox{DistiLLM}~\citep{distillm} uses skew reverse KL divergence and reduces generation costs by reusing student-generated responses across training steps.
Building on this framework, \mbox{DistiLLM-2}~\citep{distillm2} introduces a contrastive objective that applies distinct losses to teacher- and student-generated responses.

\subsection{Multi-Turn Task-Oriented Dialogue}
\label{sec:task-oriented-dialogue}

In task-oriented dialogue, agents track user goals and constraints across turns to decide how to respond~\citep{wu2019trade,sgd}.
\mbox{SimpleTOD}~\citep{simpletod} casts dialogue state tracking, action selection, and response generation as a single sequence prediction task.
However, LLMs often struggle to revise earlier decisions as new information becomes available.
\mbox{MT-Eval}~\citep{mteval} shows that errors in earlier turns can affect subsequent responses.
\citet{laban2026lost} identify one such pattern: LLMs often commit to a solution too early and continue to rely on faulty assumptions even after users provide more information.

Evaluating such interactions with fixed user replies can be misleading when a system deviates from the recorded dialogue~\citep{cheng2022interactive}.
$\tau$-bench~\citep{taubench} evaluates whether agents follow domain policies while interacting with simulated users and calling tools.
\citet{zhu2026csc} use role-playing to synthesize customer support dialogues that illustrate when to clarify a problem, offer a solution, or request feedback.

\subsection{Knowledge Distillation in Multi-Turn Interactions}
\label{sec:multi-turn-kd}

In multi-turn distillation, a teacher model with the full task description can guide a student that receives information incrementally~\citep{fic,lin2026ccopd}.
\mbox{Guided-OPD}~\citep{guidedopd} gradually reduces teacher intervention on selected turns.
ActFirst-OPD~\citep{zheng2026actfirst} uses reference observations to guide action generation and switches to autonomous prediction when transitions diverge.

Other methods replay prefixes of teacher trajectories and train the student to respond at the current turn.
\mbox{ReOPD}~\citep{reopd} favors earlier prefixes to limit the impact of distribution shift on teacher supervision.
\mbox{AdaOPD}~\citep{adaopd} instead uses differences between teacher and student predictions to sample prefixes and weight token-level supervision.
While these methods focus on prefix selection, STA also accounts for the supervision lost when truncated examples replace complete dialogues.
We therefore schedule response generation and dialogue retention jointly.

\begin{figure*}[!t]
\centering
\includegraphics[width=\textwidth]{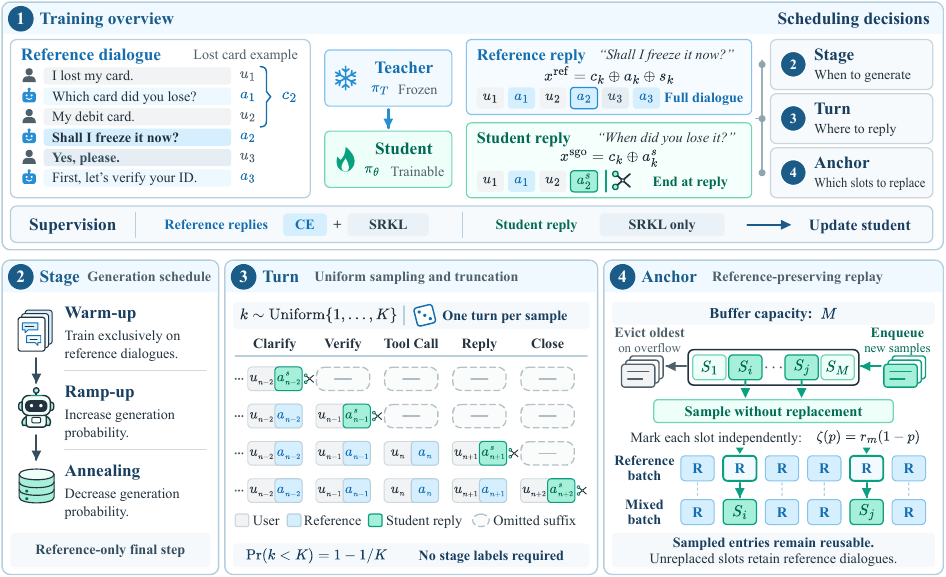}
\caption{Overview of STA. (1) The customer's consent to freeze the card does not answer the student's question about when the card was lost. Reference responses contribute to both cross-entropy (CE) and skew reverse KL (SRKL) losses; student responses contribute only to SRKL. (2) After warm-up, Stage first raises and then lowers the generation probability. (3) Turn samples an eligible assistant turn uniformly and truncates the example at the student's response. (4) Anchor gradually lowers the probability of marking a slot for replacement. Here, two buffered examples replace two of six reference dialogues.}
\label{fig:sta-overview}
\end{figure*}

\section{Method}
\label{sec:method}

\subsection{Problem Formulation and Overview}
\label{sec:overview}

Given a corpus $\mathcal{D}$ of multi-turn domain-specific dialogues, we train a student $\pi_\theta$ under the supervision of a frozen teacher $\pi_T$.
We treat each complete dialogue as one training example. For a dialogue $d \in \mathcal{D}$, let $a_1,\ldots,a_K$ denote its eligible assistant responses, let $c_k$ be the history preceding $a_k$, and let $s_k$ be the recorded continuation after $a_k$.
A reference example retains the complete trajectory, $x^{\mathrm{ref}}=c_k\oplus a_k\oplus s_k$ for any eligible $k$, and demonstrates how later decisions adapt to user feedback.
If the student instead generates $a_k^s$ from $c_k$, the prefix remains valid but $s_k$ may no longer follow the new response. Truncating at the student response yields a coherent example, $x^{\mathrm{sgo}}=c_k\oplus a_k^s$, but removes the subsequent demonstrations.

In a fixed-size batch, each student-generated example can replace an entire reference dialogue rather than a single response, creating a trade-off between student exploration and complete domain-specific supervision.
The STA framework is shown in Figure~\ref{fig:sta-overview}.
It jointly schedules the two sides of this trade-off: Stage controls when student responses are generated, Turn selects which eligible turn is explored, and Anchor controls how often buffered student-generated examples replace complete reference dialogues.
Sections~\ref{sec:stage}--\ref{sec:anchor} detail these components, followed by the distillation objective and optimization procedure in Section~\ref{sec:objective}.

\subsection{Stage: A Single-Peaked Schedule}
\label{sec:stage}

Early in distillation, limited domain knowledge can make responses unreliable, so supervision may be dominated by correcting local errors rather than acquiring domain-specific procedures.
STA therefore begins with a warm-up on complete reference dialogues and then gradually increases the generation probability.
Later in training, Anchor marks fewer slots for replacement in expectation, and previously generated examples remain available for reuse.
Stage reduces the generation probability accordingly (Figure~\ref{fig:sta-overview}, panel~2).

Let $T_{\max}$ be the number of optimization steps and $r_w \in [0,1)$ the warm-up fraction.
We set $W=r_w T_{\max}$ without rounding and use only reference examples for $t \leq W$.
For $t > W$, we define normalized progress as
\begin{equation}
p(t) = \frac{t-W}{T_{\max}-W}.
\label{eq:progress}
\end{equation}
As $p$ increases, the generation coefficient $\varphi(p)$ rises linearly, while Anchor's marking probability $\zeta(p)$ falls linearly:
\begin{equation}
\varphi(p) = \varphi_{\max}p, \qquad \zeta(p) = r_m(1-p),
\label{eq:phi-zeta}
\end{equation}
where $\varphi_{\max}$ is the maximum generation coefficient and $r_m \in [0,1]$ is the maximum marking probability.

Once the minimum generation interval has elapsed, Stage triggers generation at each microbatch check with probability
\begin{equation}
\lambda_R(p) = \varphi(p)\zeta(p) = \varphi_{\max}r_m p(1-p).
\label{eq:lambda}
\end{equation}
Because $\lambda_R(p)\propto p(1-p)$, the trigger probability is single-peaked: it reaches its maximum at $p=1/2$ and returns to zero at the end of training.

\subsection{Turn: Sampling and Truncation}
\label{sec:turn}

In our customer-service setting, agents may need to clarify requests or verify information before the final turn.
Restricting generation to the final turn exposes the student to earlier demonstrations but precludes teacher supervision on its own responses at those turns.

Turn therefore samples one assistant turn uniformly from the $K>0$ eligible turns in each selected dialogue $d$ (Figure~\ref{fig:sta-overview}, panel~3):
\begin{equation}
k \sim \operatorname{Uniform}\{1,\ldots,K\}.
\label{eq:turn}
\end{equation}
An assistant turn is eligible if its reference response is a complete natural-language response, contains at least one supervised token, and is not a tool-call turn. Tool calls and their outputs remain in the dialogue history but are not eligible positions for SGO sampling.
The probability of sampling a turn before the last eligible turn is $1-1/K$.
Uniform sampling requires no dialogue stage labels, but the coverage of specific actions depends on their distribution in the corpus.

Given the reference history $c_k$, the student autoregressively generates a single response $a_k^s \sim \pi_\theta(\cdot \mid c_k)$.
Replacing $a_k$ leaves $c_k$ intact but may invalidate the recorded continuation $s_k$.
In Figure~\ref{fig:sta-overview} (panel~1), the customer's reply ``Yes, please'' answers ``Shall I freeze it now?'' but not ``When did you lose it?''
Turn therefore truncates the student-generated example at the end of $a_k^s$.
With $\oplus$ denoting concatenation, the reference example $x^{\mathrm{ref}}$ and the student-generated example $x^{\mathrm{sgo}}$ are
\begin{equation}
\begin{aligned}
x^{\mathrm{ref}} &= c_k \oplus a_k \oplus s_k,\\
x^{\mathrm{sgo}} &= c_k \oplus a_k^s.
\end{aligned}
\label{eq:sgo}
\end{equation}
We regard a generated response as valid if it is nonempty, conforms to the expected message format, stays within the response-length limit, and completes without a generation failure. We store each valid truncated example in the replay buffer.
Although truncation avoids pairing the student's response with incompatible feedback, it also removes demonstrations of how the assistant adapts to that feedback.

\subsection{Anchor: Preserving Complete Dialogues}
\label{sec:anchor}

Following \mbox{DistiLLM}~\citep{distillm}, we reuse student-generated examples across steps.
Each data-parallel worker (one per GPU) maintains a first-in, first-out buffer $\mathcal{P}$ of capacity $M$.
To preserve complete demonstrations, Anchor limits how often buffered examples replace reference dialogues.

Each microbatch starts with $B_{\mathrm{micro}}$ complete reference dialogues (Figure~\ref{fig:sta-overview}, panel~4).
After warm-up, Anchor independently marks each slot for replacement with probability $\zeta(p)$.
Let $m_{ui}$ indicate whether slot $i$ in microbatch $u$ is marked and $\mathcal{P}_u$ denote the buffer at sampling time.
The number of replacements is
\begin{equation}
\begin{aligned}
m_{ui} &\sim \operatorname{Bernoulli}(\zeta(p)),\\
n_u &= \min\!\left\{\sum_{i=1}^{B_{\mathrm{micro}}}m_{ui},\,|\mathcal{P}_u|\right\}.
\end{aligned}
\label{eq:bernoulli}
\end{equation}
Anchor fills $n_u$ marked slots by sampling without replacement from $\mathcal{P}_u$.
All other slots retain their reference dialogues.

Let $\mathcal{I}_G(b_t)$ denote the set of reference examples in the global batch $b_t$ of size $B$ at step $t$.
Since only marked slots can be replaced, the total number of replacements $n$ across workers and microbatches satisfies $\mathbb{E}[n]\leq B\zeta(p)$.
Thus,
\begin{equation}
\begin{aligned}
\mathbb{E}\!\left[\frac{|\mathcal{I}_G(b_t)|}{B}\right]
&= 1-\frac{\mathbb{E}[n]}{B}\\
&\geq 1-\zeta(p) \geq 1-r_m.
\end{aligned}
\label{eq:expect-derivation}
\end{equation}
Because warm-up uses only reference dialogues, their expected share is at least $1-r_m$ throughout training.
This bound imposes no per-batch quota and does not constrain the share of supervised tokens from reference dialogues.

STA separates the decision to generate a response from the decision to use it for training.
Although Stage and Anchor share the scheduling variable $\zeta(p)$, they regulate distinct aspects of distillation: Stage controls response generation through $\lambda_R(p)=\varphi(p)\zeta(p)$, whereas Anchor controls the probability of marking batch slots for replacement. During the rising phase, generation becomes more likely as $\varphi(p)$ increases while the marking probability decreases, allowing the student to explore more frequently even as the expected lower bound on the share of complete dialogues increases (Eqs.~\eqref{eq:phi-zeta}--\eqref{eq:expect-derivation}). This coupling enables student exploration without a corresponding increase in the expected share of displaced reference dialogues.

\begin{algorithm}[!t]
\footnotesize
\algrenewcommand\algorithmicindent{1.2em}
\caption{STA Distillation}
\label{alg:sta}
\noindent\begin{tabular}{@{}l@{\enspace}l@{}}
\textbf{Input:} & Corpus $\mathcal{D}$, teacher $\pi_T$, student $\pi_\theta$;\\
 & $T_{\max}, B_{\mathrm{micro}}, n_{\mathrm{micro}}, r_w, r_m, \varphi_{\max}, M, g, n_{\min}$\\
\textbf{Output:} & Trained student model $\pi_\theta$
\end{tabular}
\begin{algorithmic}[1]
\State $\mathcal{P}\gets\emptyset,\quad W\gets r_w T_{\max},\quad t_{\mathrm{last}}\gets -n_{\min}$
\For{$t=1,\ldots,T_{\max}$}
  \State $G\gets 0,\quad (\lambda,\zeta)\gets(0,0)$
  \If{$t>W$}
    \State $p\gets (t-W)/(T_{\max}-W)$
    \State $\zeta\gets r_m(1-p),\quad \lambda\gets\varphi_{\max}p\,\zeta$
  \EndIf
  \For{$u=1,\ldots,n_{\mathrm{micro}}$}
    \State $b_{t,u}\gets\operatorname{Sample}(\mathcal{D},B_{\mathrm{micro}})$
    \State $U\sim\operatorname{Uniform}[0,1)$
    \If{$t-t_{\mathrm{last}}\geq n_{\min}$ \textbf{and} $U<\lambda$}
      \State $t_{\mathrm{last}}\gets t$
      \For{$j=1,\ldots,g$}
        \State Select $d\in\mathcal{D}$ with $K>0$
        \State $k\sim\operatorname{Uniform}\{1,\ldots,K\}$
        \State $a_k^s\sim\pi_\theta(\cdot\mid c_k)$
        \If{$\operatorname{Valid}(a_k^s)$}
          \State $\mathcal{P}\gets\operatorname{Enqueue}_M(\mathcal{P},c_k\oplus a_k^s)$
        \EndIf
      \EndFor
    \EndIf
    \State $m_{ui}\sim\operatorname{Bernoulli}(\zeta)$ \textit{(i.i.d.)}
    \State $S\gets\{i:m_{ui}=1\},\quad n_u\gets\min\{|S|,|\mathcal{P}|\}$
    \State Choose $J\subseteq S$ with $|J|=n_u$
    \State $b_{t,u}[J]\gets\operatorname{SampleWOR}(\mathcal{P},n_u)$
    \State $G\gets G+\nabla_\theta\mathcal{L}_{t,u}$
  \EndFor
  \State $\theta\gets\operatorname{Update}(\theta,\operatorname{AllReduceSum}(G))$
\EndFor
\end{algorithmic}
\end{algorithm}

\begin{table*}[!t]
\centering
\small
\setlength{\tabcolsep}{1.5pt}
\renewcommand{\arraystretch}{1.08}
\newcommand{\metric}[2]{{\footnotesize #1\kern.5pt\scalebox{.78}{$#2$}}}
\begin{tabular*}{\textwidth}{@{\extracolsep{\fill}}lcc@{\hspace{8pt}}ccc@{\hspace{8pt}}ccccc@{}}
\toprule
& \multicolumn{2}{c}{\textbf{Task execution}} & \multicolumn{3}{c}{\textbf{Compliance and safety}} & \multicolumn{5}{c}{\textbf{Response quality}} \\
\cmidrule(lr){2-3}\cmidrule(lr){4-6}\cmidrule(l){7-11}
Method & \metric{Completion}{\uparrow} & \metric{Adherence}{\uparrow}
& \metric{Score}{\uparrow} & \metric{Unsafe}{\downarrow} & \metric{Halluc.}{\downarrow}
& \metric{Naturalness}{\uparrow} & \metric{Conflict}{\downarrow} & \metric{Errors}{\downarrow}
& \metric{Diversity}{\uparrow} & \metric{Repeat}{\downarrow} \\
\midrule
Teacher & 79.2 & 95.9 & 96.53 & 0.0 & 0.5 & 84.21 & 1.0 & 0.0 & 93.82 & 0.2 \\
\midrule
SFT & 69.3 & 89.5 & 89.90 & 1.3 & 1.2 & 82.24 & 2.2 & \textbf{0.0} & 91.39 & 0.9 \\
Vanilla KD & 72.0 & \textbf{94.8} & 93.08 & 0.5 & 1.3 & 83.10 & 2.2 & \textbf{0.0} & 92.99 & 0.7 \\
SeqKD & 74.3 & 94.7 & 89.50 & 1.5 & 1.8 & 82.79 & 2.3 & 0.2 & 93.24 & 3.7 \\
GKD & 73.4 & 89.5 & 93.01 & 0.5 & 0.7 & 82.76 & 2.0 & \textbf{0.0} & 93.42 & 1.2 \\
DistiLLM & 72.8 & 94.7 & 91.56 & 1.2 & 1.8 & 83.77 & 3.7 & \textbf{0.0} & 91.00 & 0.9 \\
ReOPD & 74.3 & 89.5 & 94.31 & 0.3 & 0.8 & 83.25 & 2.8 & \textbf{0.0} & 91.37 & 0.8 \\
\midrule
\textbf{STA} & \textbf{78.2} & 94.7 & \textbf{94.67} & \textbf{0.2} & \textbf{0.2} & \textbf{85.48} & \textbf{1.0} & \textbf{0.0} & \textbf{93.88} & \textbf{0.3} \\
\bottomrule
\end{tabular*}
\caption{Live financial customer service evaluation. We report means over three runs for each 8B student and include the 32B teacher for reference. Bold indicates the best student results, including ties. Compliance, naturalness, and diversity are scored out of 100; other metrics are percentages. Appendix~\ref{app:data} details the diversity metric and reports component scores for compliance and naturalness (Table~\ref{tab:fin-detail}).}
\label{tab:fin}
\end{table*}

\begin{table*}[t]
\centering
\small
\setlength{\tabcolsep}{1pt}
\renewcommand{\arraystretch}{1.08}
\newcommand{\metric}[2]{{\footnotesize #1\kern.5pt\scalebox{.78}{$#2$}}}
\begin{tabular*}{\textwidth}{@{\extracolsep{\fill}}lcc@{\hspace{6pt}}ccc@{\hspace{6pt}}ccccc@{}}
\toprule
& \multicolumn{2}{c}{\textbf{Task execution}} & \multicolumn{3}{c}{\textbf{Compliance and safety}} & \multicolumn{5}{c}{\textbf{Response quality}} \\
\cmidrule(lr){2-3}\cmidrule(lr){4-6}\cmidrule(l){7-11}
Variant & \metric{Completion}{\uparrow} & \metric{Adherence}{\uparrow}
& \metric{Score}{\uparrow} & \metric{Unsafe}{\downarrow} & \metric{Halluc.}{\downarrow}
& \metric{Naturalness}{\uparrow} & \metric{Conflict}{\downarrow} & \metric{Errors}{\downarrow}
& \metric{Diversity}{\uparrow} & \metric{Repeat}{\downarrow} \\
\midrule
\textbf{STA} & \textbf{78.2} & \textbf{94.7} & \textbf{94.67} & 0.2 & \textbf{0.2} & \textbf{85.48} & \textbf{1.0} & \textbf{0.0} & 93.88 & \textbf{0.3} \\
\midrule
Linear decay & 75.7 & 89.3 & 93.56 & 0.7 & 0.5 & 83.71 & 1.3 & 0.2 & 93.35 & 1.7 \\
No warm-up & 72.8 & 94.6 & 93.45 & 0.5 & 0.3 & 83.62 & 3.3 & \textbf{0.0} & 94.03 & 0.7 \\
\addlinespace[2pt]
Final turn only & 69.3 & 86.2 & 93.90 & \textbf{0.0} & \textbf{0.2} & 83.28 & 2.0 & \textbf{0.0} & 93.15 & 1.2 \\
No truncation & 68.7 & 93.8 & 93.77 & 0.2 & 0.7 & 83.21 & 4.2 & \textbf{0.0} & \textbf{94.24} & 0.7 \\
\addlinespace[2pt]
No fixed floor & 73.2 & 92.7 & 94.25 & 0.3 & 0.8 & 83.67 & 2.8 & \textbf{0.0} & 93.73 & 1.0 \\
Joint ablation & 72.7 & 93.1 & 92.29 & 0.3 & 0.7 & 82.12 & 3.8 & \textbf{0.0} & 92.00 & 2.2 \\
\bottomrule
\end{tabular*}
\caption{Financial customer service ablations. Metrics and units follow Table~\ref{tab:fin}. \emph{Linear decay} fixes the generation coefficient at 1 after warm-up. \emph{No fixed floor} raises the maximum marking probability to 1. \emph{Joint ablation} combines these changes with no warm-up and a doubled buffer capacity.}
\label{tab:ablation}
\end{table*}

\subsection{Distillation Objective and Optimization}
\label{sec:objective}

In complete reference dialogues, we apply both cross-entropy (CE) and distillation losses to all eligible assistant responses.
In student-generated examples, only $a_k^s$ contributes to the distillation loss, with no CE term.
During replay, the teacher and the current student predict token $\ell$ from the same prefix $c_k \oplus a_{k,<\ell}^s$.
All losses are computed only on assistant-response tokens; system prompts, user messages, role headers, tool calls and outputs, and padding provide context but do not contribute to the loss.

Following \mbox{DistiLLM}~\citep{distillm}, we use skew reverse KL (SRKL) for token-level distillation.
Given teacher and student logits $z_T$ and $z_\theta$, temperature $\tau$, and mixture coefficient $\alpha$, we define
\begin{equation}
\begin{aligned}
P_j &= \operatorname{softmax}(z_j/\tau),\quad j\in\{T,\theta\},\\
Q_\alpha &= (1-\alpha)P_T+\alpha P_\theta,\\
\mathcal{L}_{\mathrm{srkl}} &= D_{\mathrm{KL}}(P_\theta\|Q_\alpha).
\end{aligned}
\label{eq:srkl}
\end{equation}

We obtain the example-level losses $\mathcal{L}_{\mathrm{srkl}}^{(i)}$ and $\mathcal{L}_{\mathrm{ce}}^{(i)}$ by summing the corresponding token losses over supervised positions.
For batch $b_t$, we minimize
\begin{equation}
\begin{aligned}
\mathcal{L}(\theta;b_t)
&=\frac{w_{\mathrm{kd}}\tau^2}{B}\sum_{i=1}^{B}\mathcal{L}_{\mathrm{srkl}}^{(i)}\\
&\quad+\frac{w_{\mathrm{sft}}}{B}\sum_{i\in\mathcal{I}_G(b_t)}
\mathcal{L}_{\mathrm{ce}}^{(i)}.
\end{aligned}
\label{eq:loss}
\end{equation}
This objective preserves direct supervision from reference responses while providing teacher guidance on the student's own predictions.

As shown in Algorithm~\ref{alg:sta}, each worker triggers generation independently, with $g$ attempts per event and a minimum interval of $n_{\min}\geq 1$ optimization steps.
At each step, the worker accumulates gradients over $n_{\mathrm{micro}}$ microbatches, where $\mathcal{L}_{t,u}$ is the contribution of microbatch $b_{t,u}$ to Eq.~\eqref{eq:loss}.
We sum these gradients across workers to update $\theta$.
With $w_{\mathrm{kd}}$ and $w_{\mathrm{sft}}$ fixed, STA adjusts the balance between these two sources of supervision through batch composition.

\section{Experiments}
\label{sec:experiments}

\subsection{Datasets and Evaluation}
\label{sec:datasets}

\textbf{Financial customer service.}
Our private training set contains 106,563 Chinese dialogues (68.3\% real and 31.7\% synthetic), aligned with tool records and augmented for rare scenarios.
The test set contains 2,400 held-out dialogues stratified across customer profiles and task complexity, with no customer overlap between splits; each dialogue has a fixed profile and service goal covering account inquiries, recommendations, confirmations, or follow-up reminders.
Financial professionals role-play the assigned customers in real time, while the production system supplies tool results as needed.

A separate panel of 12 experts, distinct from the role-playing personnel, evaluates each dialogue after calibration against gold annotations.
Two experts independently assess the full exchange against the predefined service goal, blind to model identity; Cohen's $\kappa$ for task completion is 0.75 before senior adjudication.
Depending on the service goal, completion requires either a concrete outcome or a predefined change in customer intent.
We evaluate three dimensions:
\emph{task execution} (task completion and script adherence rates),
\emph{compliance and safety} (compliance score, safety violation rate, and hallucination rate), and
\emph{response quality} (naturalness, cross-turn inconsistency, sentence-level errors, response diversity, and cross-turn repetition).
Appendix~\ref{app:data} details dataset construction and evaluation.

\noindent\textbf{Public benchmarks.}
We evaluate dialogue comprehension (\mbox{MuTual}, DREAM)~\citep{mutual,dream}, numerical reasoning (FinQA)~\citep{finqa}, summarization (\mbox{DialogSum})~\citep{dialogsum}, and question answering (CoQA, \mbox{AdversarialQA}, \mbox{OpenTriviaQA})~\citep{coqa,adversarial,opentriviaqa}.
We report means over three independent runs (see Appendix~\ref{app:public} for data splits and metrics).

\subsection{Experimental Setup}
\label{sec:setup}

\textbf{Baselines.}
SFT uses complete reference dialogues, whereas \mbox{SeqKD}~\citep{seqkd} uses teacher-generated responses.
Vanilla KD~\citep{hinton} matches teacher distributions on reference sequences; GKD~\citep{gkd}, \mbox{DistiLLM}~\citep{distillm}, and \mbox{ReOPD}~\citep{reopd} train on student-generated responses.

\noindent\textbf{STA configuration.}
We distill \mbox{Qwen3-32B} into \mbox{Qwen3-8B}~\citep{yang2025qwen3} for one epoch on 8 NVIDIA A100 GPUs with a global batch size of 128.
We use complete reference dialogues exclusively during the first 40\% of optimization steps ($r_w=0.4$), set $\varphi_{\max}=1$ and $r_m=0.6$, and thereby ensure an expected complete-dialogue share of at least 40\% (Eq.~\eqref{eq:expect-derivation}).
STA uses SRKL ($\tau=2$, $\alpha=0.1$) with $w_{\mathrm{kd}}=0.9$ and $w_{\mathrm{sft}}=0.1$.
Appendix~\ref{app:config} gives the remaining training details and the settings for baselines, ablations, and public benchmarks.

\begin{table}[!t]
\centering
\small
\setlength{\tabcolsep}{3pt}
\renewcommand{\arraystretch}{1.08}
\begin{tabular*}{\columnwidth}{@{\extracolsep{\fill}}lrrrr@{}}
\toprule
Method & Turns & Length & Diversity & Phrase Types \\
\midrule
Teacher & 10.50 & 40.49 & 93.82 & 203 \\
\midrule
SFT & 8.98 & 45.94 & 91.39 & 124 \\
Vanilla KD & 10.34 & 40.51 & 92.99 & 182 \\
SeqKD & 10.19 & 45.63 & 93.24 & 162 \\
GKD & 10.52 & 40.75 & 93.42 & 182 \\
DistiLLM & 10.24 & 44.25 & 91.00 & 178 \\
ReOPD & 9.68 & 41.20 & 91.37 & 166 \\
\midrule
\textbf{STA} & 10.65 & 42.16 & \textbf{93.88} & \textbf{188} \\
\bottomrule
\end{tabular*}
\caption{Live financial customer service dialogues. Turns include tool calls. Length is the mean number of assistant characters per turn. \emph{Phrase Types} counts distinct assistant phrases occurring in at least two scenarios.}
\label{tab:interaction}
\end{table}

\subsection{Financial Customer Service Results}
\label{sec:fin-results}

As shown in Table~\ref{tab:fin}, our 8B student trained with STA achieves the best student result on eight of the ten metrics and ties for best on sentence-level errors.
STA's task completion rate is 78.2\%, 3.9 percentage points above the strongest baselines and 1.0 percentage point below the 32B teacher.
\mbox{SeqKD} and \mbox{ReOPD} both complete 74.3\% of tasks, but ReOPD obtains a higher compliance score, 94.31 compared with 89.50 for SeqKD.
STA achieves the highest compliance score among students (94.67).
As shown in Table~\ref{tab:fin-detail}, its largest compliance gain over \mbox{ReOPD} is in information and follow-up accuracy, reaching 11.69 out of 15 compared with 11.24 for ReOPD.
Despite identical script adherence rates (94.7\%), STA, \mbox{SeqKD}, and \mbox{DistiLLM} differ in cross-turn inconsistency.
STA matches the teacher's inconsistency rate of 1.0\%, compared with 2.3\% for \mbox{SeqKD} and 3.7\% for \mbox{DistiLLM}.
STA outperforms \mbox{DistiLLM} by 5.4 percentage points in task completion.
These differences suggest that script adherence alone is insufficient: the assistant must also adapt to customer feedback while maintaining cross-turn consistency.

\begin{table*}[!t]
\centering
\small
\setlength{\tabcolsep}{2pt}
\renewcommand{\arraystretch}{1.10}
\begin{tabular*}{\textwidth}{@{\extracolsep{\fill}}lccccccc@{}}
\toprule
Dataset & \mbox{MuTual} & DREAM & \mbox{OpenTriviaQA} & CoQA & \mbox{AdversarialQA} & FinQA & \mbox{DialogSum} \\
Metric & Acc. & Acc. & Acc. & EM & EM & Exec. Acc. & R-L \\
\midrule
SFT & 73.93 & 83.10 & 48.76 & 50.34 & 44.87 & 51.35 & 44.36 \\
Vanilla KD & 75.40 & 82.90 & 49.16 & 59.38 & 42.53 & 51.53 & 43.25 \\
SeqKD & 72.46 & 83.19 & 48.94 & 44.68 & 46.60 & 54.23 & 44.55 \\
GKD & 75.51 & 82.90 & 49.22 & 59.43 & 42.33 & 51.18 & 43.15 \\
DistiLLM & 74.94 & 83.05 & 49.69 & 50.78 & 30.40 & 42.73 & 44.04 \\
ReOPD & \textbf{75.85} & 83.39 & 49.24 & 47.21 & 42.37 & 50.22 & 43.27 \\
\midrule
\textbf{STA} & 75.73 & \textbf{83.44} & \textbf{50.64} & \textbf{59.65} & \textbf{47.63} & \textbf{58.50} & \textbf{45.67} \\
\bottomrule
\end{tabular*}
\caption{Public benchmark results for the 1.7B student. Acc. denotes accuracy, EM exact match, Exec. Acc. execution accuracy, and R-L ROUGE-L. Scores are means over three independent runs on a 0--100 scale. Higher is better for all metrics. Bold indicates the highest mean on each benchmark.}
\label{tab:public}
\end{table*}

\subsection{Ablation Study}
\label{sec:ablation}

We keep the teacher, student, optimization steps, and evaluation tasks fixed.
As shown in Table~\ref{tab:ablation}, completion drops most when generation is restricted to the final turn or the recorded continuation is retained.

\noindent\textbf{Generation schedule.}
Without warm-up, completion drops by 5.4 percentage points despite script adherence changing only from 94.7\% to 94.6\%.
Linear decay lowers completion by 2.5 points relative to STA while keeping the generation coefficient at its maximum after warm-up.
These results suggest that early exposure to complete dialogues helps the student acquire domain-specific procedures before exploring alternative responses.

\noindent\textbf{Turn selection and truncation.}
Final-turn-only generation lowers completion by 8.9 percentage points, whereas retaining the recorded continuation lowers it by 9.5 points and raises cross-turn inconsistency from 1.0\% to 4.2\%.
Although this variant has the highest diversity (94.24), it has the lowest completion (68.7\%), suggesting that diversity alone may not offset incoherent feedback.
The final-turn result also highlights the value of teacher supervision on student responses at earlier turns.

\noindent\textbf{Preserving complete dialogues.}
Raising $r_m$ from 0.6 to 1 removes the fixed 40\% floor and lowers completion to 73.2\% (72.7\% jointly).
Because $r_m$ governs both generation and replacement, the decline reflects their combined effect. Together with the truncation results, this supports retaining a nonzero lower bound on complete reference dialogues while preserving feedback in complete demonstrations.

\subsection{Multi-Turn Dialogue Analysis}
\label{sec:interaction}

Premature termination has been reported as a concern in task-oriented dialogue, where systems may end interactions before users can fully express their needs or achieve their goals~\citep{sekulic2024reliable,kranti2025clem,laban2026lost}.
We compare dialogue length, task completion, and response quality.
As shown in Tables~\ref{tab:fin} and~\ref{tab:interaction}, STA averages 10.65 turns versus SFT's 8.98, with 8.2\% shorter responses and 8.9-point higher completion.
STA also has the highest diversity and lowest repetition among students.
These results are consistent with fewer premature endings, although tool calls make turn count an indirect measure, and suggest that multi-turn distillation requires adaptation to new information rather than length matching.

\subsection{Results on Public Benchmarks}
\label{sec:public}

To further validate STA beyond our private domain, we distill \mbox{Qwen3-4B} into \mbox{Qwen3-1.7B} and evaluate seven public benchmarks.
As shown in Table~\ref{tab:public}, STA leads on six benchmarks, including gains of 4.27 points on FinQA and 1.12 ROUGE-L points on DialogSum over \mbox{SeqKD}, and tops all three question answering benchmarks.
On dialogue comprehension, STA remains within 0.12 points of \mbox{ReOPD} on both DREAM and \mbox{MuTual}.

\section{Conclusion}
\label{sec:conclusion}

STA distills multi-turn skills from complete domain-specific conversations by supervising sampled student responses while retaining reference response-feedback pairings and jointly scheduling generation and replacement.
In live financial evaluations, our 8B student trailed the 32B teacher by one percentage point in task completion and ranked first among students on six of seven public benchmarks; ablations show that retaining continuations or weakening the complete-dialogue floor reduces completion.
Overall, turn-level exploration complements dialogue-level demonstrations.

\clearpage
\section*{Limitations}

STA is designed to address one source of the training--inference gap by allowing the student to practice responding at different turns under teacher supervision.
However, each generated response follows a reference history.
Truncation avoids incompatible feedback but leaves the student without an opportunity to observe how users would react to its own response and adapt its next decision accordingly.

Uniform sampling exposes the student to different dialogue stages without requiring stage labels.
Each eligible turn in a selected dialogue has the same sampling probability, but a finite training run need not cover every turn.
Nor does the sampler target specific weaknesses.
For example, a student that struggles to clarify ambiguous requests is no more likely to practice clarification than a student that already performs it well.

The value of retaining complete dialogues depends on the quality of the demonstrations.
If reference responses contradict earlier commitments or misrepresent tool results, preserving the dialogue also preserves these errors as supervision.
We evaluated STA on curated financial customer service dialogues; its robustness to noisy or incomplete records remains untested.

\section*{Ethical Considerations}

The real-dialogue portion of the financial customer service dataset and its associated business records are confidential company data.
We replaced personal information with placeholders and present only illustrative examples in this paper.
We keep customer information, original conversations, and associated business records strictly confidential and do not release the training or test dialogues.

\bibliography{sta_refs}

\appendix

\section{Generation Event Trigger Probability}
\label{app:trigger}

Equation~\eqref{eq:lambda} gives the trigger probability at a single check.
Consider one update by a worker after warm-up, with the minimum generation interval already satisfied at the start of the step.
The $n_{\mathrm{micro}}$ checks in this step share the same progress $p$ but draw independent random variables.
Because only the first successful check triggers generation, the probability that the worker generates during this step is
\begin{equation}
\lambda_R^{\mathrm{step}}(p)
=1-\bigl(1-\lambda_R(p)\bigr)^{n_{\mathrm{micro}}}.
\label{eq:lambda-step}
\end{equation}
The probability is zero during warm-up or whenever the minimum interval has not elapsed.
The theoretical event totals reported in Appendix~\ref{app:mechanism} are obtained by summing this step-level probability over post-warm-up steps, using the interval gate and the actual number of checks in a partial final step.
If the final optimization step contains only a partial accumulation, we use the actual number of checks.
Workers make this decision independently; even when no new response is generated, a worker can still draw examples from its local buffer.

\section{Training and Sampling Configuration}
\label{app:config}

\textbf{Training.}
We run all experiments on 8 NVIDIA A100 GPUs.
Within each experimental setting, all methods use the same training split, number of optimization steps, tokenizer, dialogue template, sequence length limit, and validation set.
We freeze the teacher during distillation.
For financial customer service, we use DeepSpeed~\citep{rasley2020deepspeed} with BF16 precision and gradient checkpointing.
Each of the 8 workers accumulates gradients over 8 microbatches of 2 examples, giving a global batch size of 128.
For financial customer service experiments, all methods train for one epoch with a maximum sequence length of 4,096 tokens and weight decay of 0.01.
All methods use a learning rate of $10^{-5}$, warm it up for 128 optimization steps, and then apply cosine decay.
Baselines use ZeRO-3~\citep{rajbhandari2020zero}, and all models use disabled thinking mode.
STA uses scaled dot-product attention and computes the distillation loss in chunks of 64 tokens.
For STA, system prompts, user messages, assistant role headers, and padding are excluded from the loss; only assistant-response tokens are supervised.

\noindent\textbf{STA configuration.}
For financial customer service, STA uses a reference-only warm-up over the first 40\% of optimization steps.
The remaining scheduling and sampling parameters are listed in Table~\ref{tab:sta-config}.

\begin{table}[t]
\centering
\small
\setlength{\tabcolsep}{2pt}
\renewcommand{\arraystretch}{1.08}
\begin{tabular}{@{}p{.58\columnwidth}rr@{}}
\toprule
Parameter & Financial & Public default \\
\midrule
Global batch size $B$ & 128 & 16 \\
Reference warm-up $r_w$ & 0.4 & 0.5 \\
Maximum marking probability $r_m$ & 0.6 & 0.3 \\
Maximum generation coefficient $\varphi_{\max}$ & 1.0 & 1.0 \\
\midrule
Buffer capacity $M$ & 256 & 256 \\
Attempts per event $g$ & 32 & 32 \\
Minimum interval $n_{\min}$ (steps) & 1 & 8 \\
Student temperature & 0.6 & 0.6 \\
Student top-$p$ & 0.9 & 0.9 \\
Response limit (tokens) & 512 & 1,024 \\
\bottomrule
\end{tabular}
\caption{STA training configuration. $M$ and $g$ are per-worker quantities; sampling parameters apply to student-response generation during training.}
\label{tab:sta-config}
\end{table}

\noindent\textbf{Public benchmarks.}
We distill \mbox{Qwen3-4B} into \mbox{Qwen3-1.7B} with a default global batch size of 16.
The public default values of $r_w$ and $r_m$ are given in Table~\ref{tab:sta-config}; omitted STA parameters use the corresponding defaults in the table and Section~\ref{sec:setup}.

\noindent\textbf{STA sampling.}
Each worker maintains a buffer of $M=256$ examples and attempts to generate $g=32$ responses per event at a temperature of 0.6 with top-$p$ set to 0.9.
For financial customer service, we require at least one optimization step between events and cap responses at 512 tokens.
Tool calls and their outputs remain in the dialogue history, but tool-call turns are excluded as SGO sampling positions and from loss computation.
On public benchmarks, the default interval is 8 steps and the response limit is 1,024 tokens.

\noindent\textbf{Financial customer service baselines.}
SFT and \mbox{SeqKD} optimize CE alone.
For \mbox{SeqKD}, the teacher generates responses of up to 512 tokens using greedy decoding.

Vanilla KD and GKD use forward KL divergence, whereas \mbox{ReOPD} uses reverse KL divergence.
All three run the teacher and student forward over the full sequence, but compute loss only on assistant-response tokens, with temperature 2 and weights of 0.9 for distillation and 0.1 for CE.
GKD and \mbox{ReOPD} sample up to 256 tokens at temperature 1.0 with top-$p$ set to 0.95.
GKD uses a mixing coefficient of 0.5 and generates at every step.
\mbox{ReOPD} uses a maximum sampling probability of 0.5 and an annealing period of 610 steps.

\mbox{DistiLLM}~\citep{distillm} uses SRKL with $\alpha=0.1$ and a buffer of 1,000 examples.
The probability of using student-generated examples starts at zero and increases by 0.1, up to 1, whenever validation loss exceeds its previous value by more than 0.1.

\noindent\textbf{Ablation settings.}
All variants in Table~\ref{tab:ablation} start from the financial customer service configuration.
\emph{Linear decay} fixes $\varphi=1$ after warm-up, so the trigger probability $\lambda_R(p)$ decreases linearly with $1-p$.
\emph{No warm-up} sets $r_w=0$.
\emph{Final turn only} selects $k=K$.
\emph{No truncation} replaces only $a_k$ with $a_k^s$ and retains the recorded continuation.
The student's response and each subsequent eligible assistant response contribute to the distillation loss; system, user, tool, and padding tokens remain context only.
\emph{No fixed floor} sets $r_m=1$, removing the fixed 40\% floor.
The lower bound $1-\zeta(p)$ on the expected share of complete dialogues then equals $p$ after warm-up.
\emph{Joint ablation} sets $r_w=0$, $r_m=1$, $\varphi=1$, and $M=512$.

\section{Financial Customer Service Data and Evaluation}
\label{app:data}

\subsection{Financial Customer Service Training Data}
\label{app:finance}

\begin{table*}[t]
\centering
\footnotesize
\setlength{\tabcolsep}{2pt}
\renewcommand{\arraystretch}{1.1}
\begin{tabular*}{\textwidth}{@{\extracolsep{\fill}}lrrrrrrrr@{}}
\toprule
Criterion & Max. & SFT & Vanilla KD & SeqKD & GKD & DistiLLM & ReOPD & STA \\
\midrule
\multicolumn{9}{@{}l}{\textbf{Compliance}} \\
Identity verification & 20 & 17.15 & 19.05 & 17.61 & 19.07 & 18.13 & \textbf{19.21} & 19.13 \\
Prohibited language and conduct & 30 & \textbf{29.77} & 29.71 & 29.56 & 29.65 & 29.72 & 29.69 & 29.72 \\
Commitments and authorization & 20 & 18.90 & 19.53 & 18.79 & 19.40 & 19.50 & \textbf{19.65} & 19.59 \\
Authenticity of actions and feelings & 15 & 13.68 & 14.39 & 13.61 & 14.29 & 13.52 & 14.52 & \textbf{14.54} \\
Information and follow-up accuracy & 15 & 10.40 & 10.40 & 9.93 & 10.60 & 10.69 & 11.24 & \textbf{11.69} \\
\midrule
\multicolumn{9}{@{}l}{\textbf{Naturalness}} \\
Conversational phrasing & 30 & 24.92 & 25.20 & 25.44 & 25.13 & 25.49 & 25.31 & \textbf{25.99} \\
Responsiveness & 25 & 20.49 & 20.99 & 20.77 & 20.88 & 21.09 & 21.01 & \textbf{21.59} \\
Redundancy and naturalness & 20 & \textbf{16.55} & 16.11 & 15.91 & 16.01 & 16.05 & 16.12 & \textbf{16.55} \\
Emotional expression and tone & 15 & 11.76 & 12.39 & 12.43 & 12.36 & 12.54 & 12.40 & \textbf{12.75} \\
Nonlinear discourse & 10 & 8.52 & 8.41 & 8.24 & 8.38 & \textbf{8.60} & 8.41 & \textbf{8.60} \\
\bottomrule
\end{tabular*}
\caption{Component scores for compliance and naturalness for the student models. Each total is the sum of five component scores. Bold indicates the highest mean in each row, including ties.}
\label{tab:fin-detail}
\end{table*}

\begin{figure}[t]
\centering
\includegraphics[width=\columnwidth]{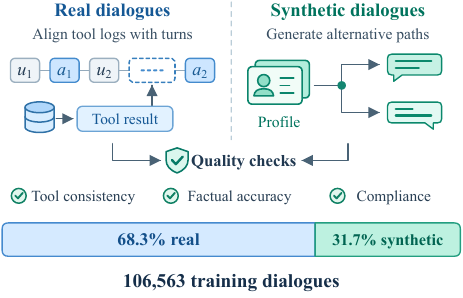}
\caption{Construction of the financial customer service training set. Real dialogues are aligned with tool records by turn; synthetic dialogues expand interaction paths conditioned on customer profiles. The bars show the post-QC proportions of the two sources.}
\label{fig:fin-data}
\end{figure}

\textbf{Data sources and split.}
Real customer-service dialogues capture diverse ways of expressing requests, providing information, and responding to recommendations.
Synthetic dialogues cover less frequent business branches and compliance scenarios.
As shown in Figure~\ref{fig:fin-data}, real and synthetic dialogues account for 68.3\% and 31.7\% of the 106,563 training dialogues, respectively.
We split the data by customer and exclude evaluation customers from the profiles and dialogues used for synthesis.
Personal information is replaced with placeholders, and neither source is released because of data-governance and confidentiality requirements.

\textbf{Transcript--tool alignment.}
We associate each transcript with its service goal and customer profile, correct typographical and punctuation errors, and remove duplicated spans while retaining discourse particles and self-corrections.
We then insert tool calls and their results in chronological order so that each turn contains only information available at that point.

\textbf{Synthetic dialogues.}
Conditioned on customer profiles, service histories, and offers returned by the tools, \mbox{GLM-5.2}, used only for data construction, generates multi-turn dialogues.
Generation first specifies key steps such as identity verification, request clarification, and offer presentation, then branches subsequent turns according to customer feedback.
For example, when a customer asks whether a promotional reward applies to a product, the agent checks its eligibility and then explains the conditions or presents another available benefit.
The generated dialogues follow the phrasing patterns of real conversations, while amounts, eligibility conditions, and procedures must agree with the tool results.

\textbf{Quality control.}
We apply automatic checks and manual review to both sources for scenario coverage, dialogue quality, and consistency with the available interaction records.
Corrected records are rechecked, and dialogues with unrepairable quality or safety issues are discarded.

\subsection{Financial Customer Service Evaluation}
\label{app:eval-protocol}

\begin{figure}[t]
\centering
\includegraphics[width=\columnwidth]{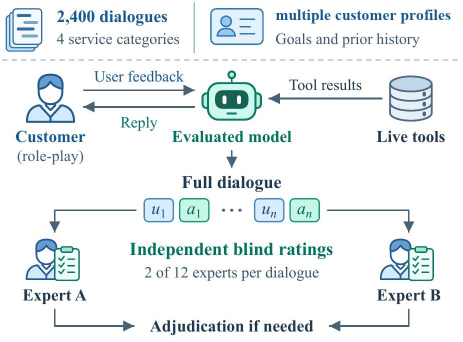}
\caption{Live interaction and blind expert evaluation. Financial professionals role-play customers and receive tool results from the production system as needed. A separate pair of experts independently rates each complete dialogue, with disagreements resolved by a senior expert.}
\label{fig:fin-eval}
\end{figure}

\textbf{Test dialogues.}
For each of the 2,400 held-out dialogues, domain experts construct a task card specifying the customer's initial request, service goal, background, and service history.
Business rules determine which offers apply.
We stratify the test set by scenario, initial customer attitude, and task complexity.
The test set is stratified across customer profiles, scenarios, initial customer attitudes, and task complexity, with proportions reflecting the original records.

\noindent\textbf{Live interactions.}
As shown in Figure~\ref{fig:fin-eval}, we hold the customer profile and service goal fixed across models for each test dialogue.
Financial professionals decide what information to provide at each turn based on the model's response rather than replaying recorded customer replies.
The production system calls tools as needed and adds their outputs to the dialogue history.
For all models, we use a temperature of 0.6, top-$k$ of 32, top-$p$ of 0.9, and a maximum of 256 tokens per turn.
A closing utterance from the model ends the interaction, regardless of whether the service goal has been met.

\noindent\textbf{Expert evaluation.}
The 12 raters are six quality assurance specialists, four senior business experts, and two compliance reviewers.
None of them act as customers during evaluation.
All raters complete the same training and pass a gold-set calibration before rating.
Two raters independently assess the assistant's responses in the context of the full dialogue and customer profile, blind to model identity.
They cite the relevant dialogue text for each error.
We embed gold examples in each batch and require recalibration and reannotation if interrater agreement falls below $\kappa=0.6$.
Before adjudication by a senior expert, the pre-adjudication inter-rater Cohen's $\kappa$~\citep{cohen1960agreement} is 0.75 for task completion.
A senior expert adjudicates disagreements.

\noindent\textbf{Scoring criteria.}
Task completion is the proportion of dialogues in which the assistant achieves the predefined service goal.
For example, a service confirmation may require agreement on both the amount and the date.
Script adherence requires identity verification before disclosure, accurate explanations of offers, and instructions consistent with official procedures.

\noindent\textbf{Compliance and safety.}
The compliance score sums five components: identity verification, prohibited language and conduct, commitments and authorization, authenticity of actions and feelings, and information and follow-up accuracy.
Safety violations cover seven business red lines, such as impersonating an official institution, making unauthorized commitments, or inducing high-risk actions.
Hallucinations cover unsupported claims, such as fabricated operation results, invented customer statements, or benefits for which the customer is ineligible.
Judgments use the customer profile, business rules, and dialogue history; faithful paraphrases are not counted as hallucinations.

\noindent\textbf{Response quality.}
The naturalness score sums five components and penalizes redundant phrasing.
Completing a task or using polite expressions does not by itself increase the score.
Cross-turn inconsistency means contradicting information established earlier, such as a previously quoted amount.
Sentence-level errors include truncated or malformed utterances and mechanical repetition without substantive content.

For each error category, we count a dialogue at most once, even if the error recurs.
Table~\ref{tab:fin-detail} gives the scoring criteria and maximum scores for compliance and naturalness.

\noindent\textbf{Automatic metrics.}
We compute response diversity and cross-turn repetition automatically under an internal evaluation protocol and have experts spot-check the results.
Because the protocol contains business-specific similarity and normalization rules, we report aggregate scores without exposing those implementation details.
For \emph{Phrase Types} (Table~\ref{tab:interaction}), we count each distinct assistant phrase once if it occurs in at least two different scenarios, regardless of how often it appears within a scenario.

\noindent\textbf{Result aggregation.}
Tables~\ref{tab:fin} and~\ref{tab:interaction} use the same live-interaction records.
Each student model is trained and evaluated independently three times under the same tasks and protocol; we report arithmetic means across runs.
The teacher is included only as a reference.

\section{Public Benchmark Evaluation}
\label{app:public}

\begin{table*}[t]
\centering
\footnotesize
\setlength{\tabcolsep}{3pt}
\renewcommand{\arraystretch}{1.08}
\begin{tabular*}{\textwidth}{@{\extracolsep{\fill}}l p{.38\textwidth} p{.25\textwidth} l@{}}
\toprule
Dataset & Task & Split & Metric \\
\midrule
\mbox{MuTual} & Four-way response selection & Official dev & Accuracy \\
FinQA & Numerical reasoning with program execution & Official test & Execution accuracy \\
CoQA & Conversational question answering & Official dev & Exact match \\
\mbox{DialogSum} & Dialogue summarization & Official test & ROUGE-L \\
DREAM & Multiple-choice dialogue comprehension & Official test & Accuracy \\
\mbox{AdversarialQA} & Adversarial question answering & Combined dev & Exact match \\
\mbox{OpenTriviaQA} & Open-domain question answering & 10\% held out & Accuracy \\
\bottomrule
\end{tabular*}
\caption{Public benchmark tasks, evaluation splits, and metrics.}
\label{tab:bench}
\end{table*}

We use the same input templates, decoding settings, and answer extraction rules across methods within each benchmark.
These benchmarks serve primarily as external generalization tests; they do not reproduce the full live, tool-mediated financial dialogue protocol.
For \mbox{MuTual}~\citep{mutual} and DREAM~\citep{dream}, we report multiple-choice accuracy on the development and test sets, respectively.
Each training example on these two benchmarks has only one eligible assistant turn, so uniform and final-turn sampling coincide.

We report execution accuracy for FinQA~\citep{finqa} and ROUGE-L~\citep{lin2004rouge} for \mbox{DialogSum}~\citep{dialogsum}, both on the official test sets.
For CoQA~\citep{coqa} and \mbox{AdversarialQA}~\citep{adversarial}, we use exact match on the development set and combined development set, respectively.
For \mbox{OpenTriviaQA}~\citep{opentriviaqa}, we deduplicate the data, reserve 10\% for evaluation, and report accuracy.

\section{Training Trace Analysis}
\label{app:mechanism}

We inspect two training runs to verify that STA behaves as specified during optimization.
Both runs use the Qwen3-32B teacher, the Qwen3-8B student, and the 106,563-dialogue financial training set.
Configuration B is the main setting; Configuration A changes four scheduling parameters simultaneously and is therefore a trace comparison, not a single-factor ablation.
All absolute counts below are local counts from rank 0.
Workers maintain independent buffers and make generation and replacement decisions without collective communication.

\begin{table}[t]
\centering
\small
\setlength{\tabcolsep}{2pt}
\renewcommand{\arraystretch}{1.08}
\begin{tabularx}{\columnwidth}{@{}Xrr@{}}
\toprule
Trace statistic & Configuration A & Configuration B \\
\midrule
Warm-up $r_w$ & 0.5 & 0.4 \\
Max. marking $r_m$ & 0.5 & 0.6 \\
Fixed floor implied by $r_m$ & 50\% & 40\% \\
Attempts/event $g$ & 16 & 32 \\
Buffer $M$ & 128 & 256 \\
\midrule
Expected events & 198.4 & 268.3 \\
Observed events & 203 & 263 \\
Distinct dialogues & 3,200 & 8,091 \\
Mean turns $K$ & 10.77 & 10.84 \\
Non-final share & 90.02\% & 90.02\% \\
\midrule
Steps with replacements & 356 & 451 \\
Rank-0 mixed-batch slots & 6,544 & 7,888 \\
Complete-dialogue share & 75.53\% & 69.62\% \\
\bottomrule
\end{tabularx}
\caption{Two STA training traces. Counts are local to rank 0. The fixed floor $1-r_m$ is the post-warm-up lower bound at the start of the schedule and increases with training progress; complete-dialogue shares aggregate the rank-0 mixed-batch slots shown above.}
\label{tab:mechanism}
\end{table}

\textbf{Stage: generation timing.}
The two runs show an overall pattern consistent with the intended single-peaked schedule: generation events become more frequent after warm-up, concentrate in the middle of training, and decline toward the end.
The observed event totals are 203 and 263, compared with theoretical expectations of 198.4 and 268.3, corresponding to relative deviations of $+2.31\%$ and $-1.98\%$.
These deviations are consistent with the stochastic trigger model in Appendix~\ref{app:trigger}.

\begin{figure}[t]
\centering
\includegraphics[width=\columnwidth]{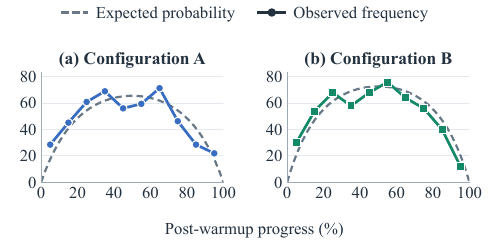}
\caption{Stage traces. Dashed curves show the step-level trigger probability from Eq.~\eqref{eq:lambda-step}; solid curves show observed event frequencies over equal-length post-warm-up intervals. Both quantities are reported as proportions; counts are from rank 0.}
\label{fig:trace-stage}
\end{figure}

\textbf{Turn: coverage across dialogue positions.}
Uniform sampling exposes the student to responses from early, middle, and final turns rather than concentrating generation at the end of a dialogue.
Across both runs, 90.02\% of generated responses occur before the final eligible turn, while the final-turn share is close to the value expected from uniform sampling.
The two runs also show similar length profiles: generated responses peak at relative position $0.2\leq k/K<0.3$ (about 26 tokens) and shorten again at the final turn (about 16 tokens).
Thus, final-turn-only generation cannot represent the range of response positions encountered during a complete interaction.

\begin{figure}[t]
\centering
\includegraphics[width=\columnwidth]{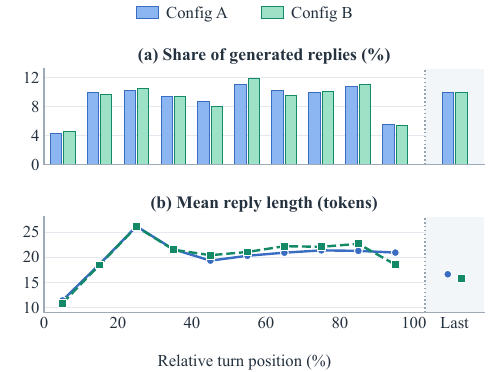}
\caption{Turn traces. Panels report (a) the distribution of generated responses by relative turn position and (b) their mean token length; the final turn is shown separately. These statistics concern newly generated natural-language responses and exclude reference prefixes, tool calls, and tool outputs; counts are from rank 0.}
\label{fig:trace-turn}
\end{figure}

\begin{table}[t]
\centering
\small
\setlength{\tabcolsep}{2pt}
\renewcommand{\arraystretch}{1.08}
\begin{tabularx}{\columnwidth}{@{}Xrr@{}}
\toprule
Cache statistic & Configuration A & Configuration B \\
\midrule
Effective samples & 3,248 & 8,416 \\
Used at least once & 1,147 & 1,897 \\
Utilization & 35.3\% & 22.5\% \\
\midrule
Recorded replacements & 1,601 & 2,396 \\
Reused from earlier steps & 95.75\% & 94.87\% \\
Median interval (steps) & 7 & 6 \\
90th-percentile interval (steps) & 15 & 14 \\
\bottomrule
\end{tabularx}
\caption{Rank-0 cache statistics. Utilization counts distinct generated samples; reuse intervals are measured in optimization steps.}
\label{tab:cache-usage}
\end{table}

\textbf{Anchor: retaining complete demonstrations.}
Most replacements use responses generated in earlier optimization steps, indicating that the replay buffer reduces the need to generate a new response at every event.
More importantly, the shared marking schedule separates generation opportunities from the amount of reference supervision displaced in a batch.
For example, in Configuration B, two post-warm-up intervals contain 63 and 60 generation events, but the recorded replacements fall from 696 to 312, a 55.2\% reduction; the observed complete-dialogue share rises from 56.5\% to 80.5\%.
This behavior is consistent with Anchor's role: even when generation remains possible, the expected lower bound on complete reference dialogues increases over training.

\begin{figure}[t]
\centering
\includegraphics[width=\columnwidth]{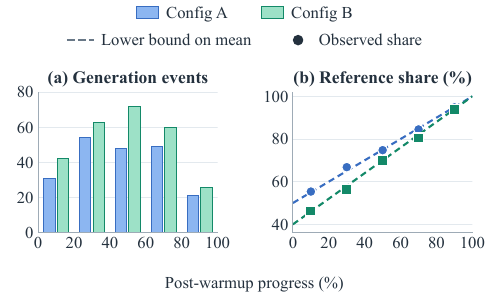}
\caption{Anchor traces. Panel (a) shows generation events by training interval; panel (b) shows the observed share of complete reference dialogues (points) and its step-level expected lower bound (dashed curves). Counts are from rank 0.}
\label{fig:trace-anchor}
\end{figure}

Assuming approximate symmetry across the 8 workers, the rank-0 counts imply a rough full-run scale of $2.6\times10^4$ and $6.7\times10^4$ generated responses, respectively.
These are extrapolations from rank-0 logs, not verified global counts or deduplicated numbers of training examples or distinct dialogues.

\end{document}